\documentclass{article}
\usepackage[T1]{fontenc}
\usepackage{microtype}
\usepackage{graphicx}
\usepackage{booktabs}
\usepackage{float}
\usepackage{hyperref}

\usepackage[preprint]{icml2027}
\usepackage{amsmath,amssymb,mathtools}
\usepackage[capitalize,noabbrev]{cleveref}
\usepackage{xcolor}
\usepackage{pgfplots}\pgfplotsset{compat=1.17}
\newcommand{\pk}{PRO-KV}
\icmltitlerunning{Your KV Cache Quantizer Forgot to Subtract the Mean}

\begin{document}
\twocolumn[
  \icmltitle{Your KV Cache Quantizer Forgot to Subtract the Mean: Pre-RoPE Offset Removal with PRO-KV}
  \begin{icmlauthorlist}
    \icmlauthor{Riyas Mohamed Wazir Mohamed}{ntu}
    \icmlauthor{Yutong Gou}{ntu}
    \icmlauthor{Jifan Shi}{ntu}
    \icmlauthor{Cheng Long}{ntu}
  \end{icmlauthorlist}
  \icmlaffiliation{ntu}{College of Computing and Data Science, Nanyang Technological University, Singapore}
  \icmlcorrespondingauthor{Riyas Mohamed Wazir Mohamed}{riyasmoh001@e.ntu.edu.sg}
  \icmlkeywords{KV cache, quantization, inference engines}
  \vskip 0.3in
]
\printAffiliationsAndNotice{}
\setcounter{footnote}{1}

\begin{abstract}
KV cache quantization in inference engines can break a model entirely: with every layer quantized, vLLM's TurboQuant (k3v4) and int4 and llama.cpp's q4\_0 all drop Qwen2.5-7B from 80\% to 0\% on GSM8K. We trace these collapses to one cause: every key carries a large offset shared by all tokens, and the quantizer spends its range on it. To this end, we propose \pk{}, which estimates one mean from each request's prompt, subtracts it before the rotary position embedding (RoPE) and adds it back exactly, with no training, calibration or change to the cache format. Across six model families and contexts up to 256K tokens, \pk{} restores accuracy wherever these formats collapse a model, raising Qwen3-4B under TurboQuant from 1 to 38 of 60 AIME problems, and it matches or beats vLLM's TurboQuant workaround of keeping four layers in 16-bit precision on multi-key retrieval. Notably, we find that subtracting a mean after RoPE can lower accuracy below the format alone, whereas \pk{}'s prompt mean matches or outperforms a mean calibrated offline on 131K tokens.
\end{abstract}

\section{Introduction}\label{sec:intro}
\begin{table*}[t]\centering\small
\caption{Token-Wise KV Cache Formats Shipped by Inference Engines. All three quantize each key on its own, and none subtracts a mean.}\label{tab:formats}
\setlength{\tabcolsep}{4pt}\begin{tabular}{lllllll}\toprule
Format & Engine & Rotation & Scale Shared By & Key Bits & Mean Subtracted & Layer Skip\\\midrule
TurboQuant k3v4 & vLLM & Hadamard & Whole Key (Norm) & 3 & No & First/Last 2 Layers\\
int4 & vLLM & Randomized Hadamard & Token $\times$ KV Head & 4 & No & None\\
q4\_0 & llama.cpp & Hadamard & 32-Element Block & 4 & No & None\\\bottomrule
\end{tabular}\end{table*}
During decoding, a large language model stores a key and a value vector for every previous token, in a key--value (KV) cache that grows with both context length and batch size and has become a main bottleneck in the memory and speed of serving \citep{liu2024kivi, gao2025rethinking}. Quantization addresses this by storing the cache in fewer bits.

In practice, models are served through inference engines such as vLLM \citep{kwon2023vllm} and llama.cpp \citep{llamacpp}, and both offer KV cache quantization as an option. The formats they offer are token-wise by design: they quantize each key as soon as it is written, with one scale per token or per small block, and never wait for later tokens. In contrast, research methods reach lower bit widths by changing how the cache is stored, for example by grouping keys per channel (KIVI \citep{liu2024kivi}, KVQuant \citep{hooper2024kvquant}), keeping recent tokens in 16-bit precision (OScaR \citep{su2026oscar}), or matching keys to a codebook (NSNQuant \citep{son2025nsnquant}). However, few of these methods are used in production: as \citet{gao2025rethinking} find, finer-grained quantization limits GPU utilization, and a 16-bit window of recent tokens complicates PagedAttention, which expects every page to hold one tensor type. As a result, the formats engines actually ship remain simple token-wise quantizers. We study three such formats: TurboQuant \citep{zandieh2026turboquant} as implemented in vLLM, vLLM's own int4 format, and llama.cpp's q4\_0 \citep{llamacpp}.\footnote{vLLM's TurboQuant differs from the original: it implements the MSE-optimized variant with a Hadamard transform in place of a random rotation, without the 1-bit QJL \citep{zandieh2025qjl} residual correction or the outlier-channel split, and quantizes values uniformly. We evaluate the version vLLM ships.}

Despite their differences in rotation, grouping and codebook, we find that these formats share one weakness: every key carries a large component that is the same for all tokens, which we call the \emph{key offset}. The quantizer spends its range on this offset, even though the offset does not distinguish one token from another, and all three formats lose accuracy because of it. For example, with every layer quantized, vLLM's TurboQuant k3v4 preset (3-bit keys, 4-bit values) drops Qwen3-4B from 41 to 1 of 60 AIME problems. vLLM observed a similar drop on Qwen3-4B, of about 30 points on GSM8K, and in response keeps the first two and last two layers of every dense model in 16-bit precision, a layer skip that its code describes as ``empirically required'' without identifying a cause \citep{vllm031tqconfig}. The formats that ship without a layer skip lose accuracy in the same way: vLLM's int4 and llama.cpp's q4\_0 both collapse Qwen2.5-7B on GSM8K from about 80\% to 0\%.

To this end, we propose \pk{} (pre-RoPE offset removal), a training and calibration-free add-on that removes the key offset before quantization and adds it back exactly afterwards, so that each engine's cache format stays unchanged. Our contributions are summarized as follows:
\begin{itemize}\itemsep1pt
  \item \textbf{We identify the key offset as a shared cause of accuracy loss in shipped KV cache formats.} It holds 53--78\% of the key energy in standard-attention models, and it inflates the error of every token-wise format we study. We also find that vLLM's layer skip is a costly workaround for it. For example, on Qwen3-4B the skip raises the key storage of the k3v4 preset from 3.1 to 4.6 bits per element, so vLLM fits 27\% fewer tokens into the same memory (Sections~\ref{sec:formats} and~\ref{sec:offset}).
  \item \textbf{We propose \pk{} and implement it inside vLLM.} \pk{} estimates one mean key per layer and KV head from the first chunk of the prompt, before the rotary position embedding (RoPE) is applied, and stores it as one 16-bit vector. For each new key, it rotates this mean to the key's position, subtracts it before quantizing, and adds it back after dequantizing. One pre-RoPE mean holds across more than 100K positions, whereas one post-RoPE mean does not: it leaves about twice the key error and, on Llama-3.1-8B at 128K tokens, lowers multi-key retrieval to 15\%, against 48\% for \pk{}. We implement \pk{} in vLLM for its TurboQuant and int4 formats and validate it against our reference at the unit, cache, logit and task level (Section~\ref{sec:method}).
  \item \textbf{We conduct extensive experiments across six model families, three formats and context lengths up to each model's maximum.} The results show that \pk{} restores near-16-bit accuracy wherever TurboQuant (k3v4), int4 and q4\_0 collapse a model, and recovers about half of the loss where they degrade it at the longest contexts. For example, Qwen3-4B goes from 0\% to 92\% on multi-key retrieval under k3v4 (16-bit: 97\%). Moreover, with every layer quantized, \pk{} matches or beats vLLM's layer skip on multi-key retrieval for every model we test: on Llama-3.1-8B at 128K, it scores 48\% against 33\% for the skip. On AIME, \pk{} restores Qwen3-4B under k3v4 to 38 of 60 problems (Section~\ref{sec:exp}).
  \item \textbf{We show that \pk{} needs no calibration.} A mean estimated from the prompt matches a mean calibrated offline on 131K tokens of WikiText-2 on WikiText-2 itself, and leaves less key error on every other text we test. The calibrated mean never significantly beats \pk{} on accuracy, and it falls behind at 128K tokens: on Llama-3.1-8B, 31\% against 48\% on multi-key retrieval. This holds even on AIME, where \pk{}'s mean comes from prompts as short as 36 tokens (Sections~\ref{sec:calib} and~\ref{sec:ablation}).
  \item \textbf{We also report the cases \pk{} does not fully fix.} With int4 at 256K tokens, \pk{} does not recover Ministral-3-8B (57\% against 70\% in 16-bit), and under k3v4 it raises Ministral-3-8B from 29\% to 49\%, above the layer skip's 34\% but still well below 16-bit precision.
\end{itemize}

\section{Preliminaries}\label{sec:formats}
\paragraph{KV cache in inference engines.} During decoding, each new token attends to the keys and values of all earlier tokens, which engines store in a KV cache split into fixed-size pages \citep{kwon2023vllm} and write as soon as each token is processed. As a result, a cache format has to quantize each token on its own, without waiting for later tokens. We call such formats \emph{token-wise}.

\paragraph{Hadamard rotation.} A Hadamard matrix is orthogonal and has entries of equal magnitude, so it changes the direction of a key but not its length. Quantizers apply it before rounding to spread large values in a few channels across all channels. The randomized Hadamard transform (RHT) first flips the sign of each element at random, with a fixed seed, and then applies the Hadamard matrix \citep{tseng2024quip}.

\paragraph{Formats we study.} The formats we study quantize keys after the rotary position embedding (RoPE) is applied, which rotates each key by an angle that depends on its position \citep{su2021roformer}. Table~\ref{tab:formats} summarizes the three formats.
\begin{itemize}\itemsep1pt
  \item \emph{TurboQuant in vLLM} \citep{zandieh2026turboquant} normalizes each key, applies a Hadamard rotation, rounds each element to a fixed codebook, and stores the key's norm in 16 bits. Its k3v4 preset uses 3-bit keys and 4-bit values. As noted in Section~\ref{sec:intro}, vLLM keeps the first two and last two layers of dense models in 16-bit precision under every TurboQuant preset by default.
  \item \emph{int4 in vLLM} applies an RHT to each key and quantizes it to 4 bits with one scale and zero point per token and KV head.
  \item \emph{q4\_0 in llama.cpp} applies a plain Hadamard rotation, without random signs, and quantizes keys to 4 bits in blocks of 32 elements, each with one 16-bit scale. llama.cpp added this rotation in April 2026 \citep{llamacpp_attnrot}, after TurboQuant popularized rotation for KV caches.
\end{itemize}
The three formats differ in rotation, grouping and codebook. However, all three set their step size from the key itself, through its norm or its largest element, and none subtracts a mean before quantizing. Section~\ref{sec:offset} shows why this combination is costly.

\section{Keys Carry a Shared Offset}\label{sec:offset}
\begin{figure*}[t]\centering
\includegraphics[width=\textwidth]{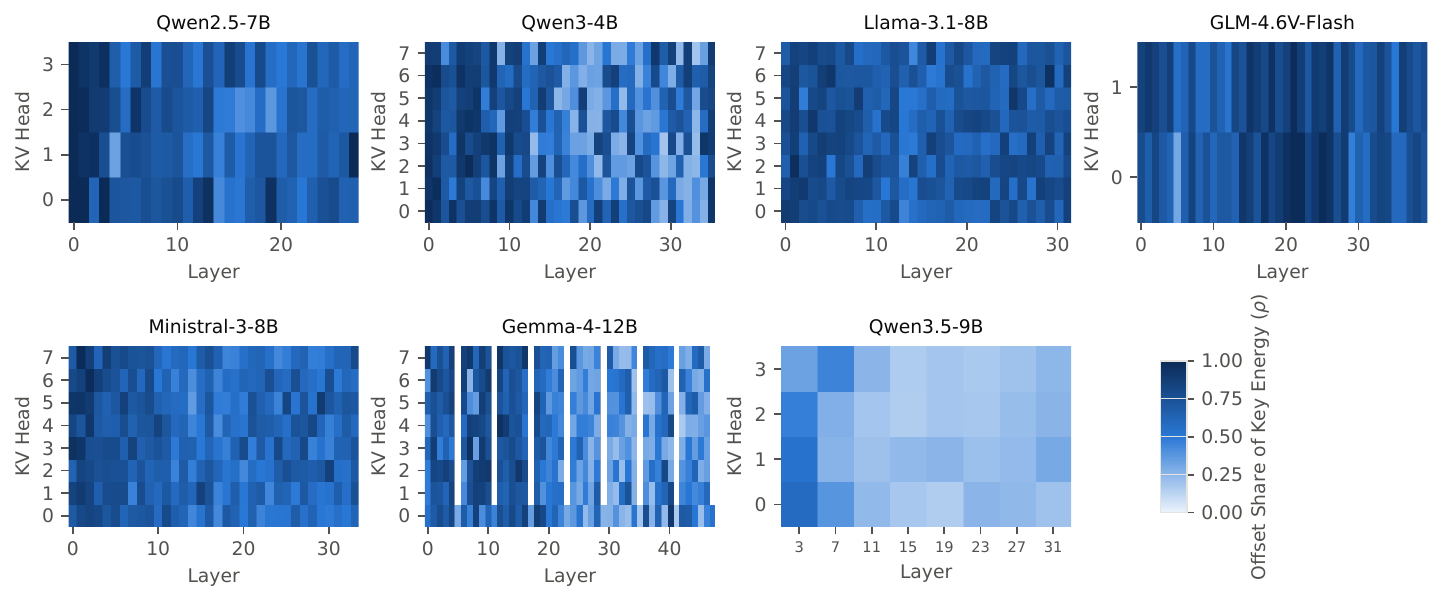}
\caption{Offset Share of Key Energy ($\rho$) for Every Layer and KV Head, measured before RoPE on WikiText-2. White: Gemma-4-12B's full-attention layers have one KV head. Qwen3.5-9B caches keys only in its 8 full-attention layers.}\label{fig:rho}
\end{figure*}
\paragraph{Rotation spreads the offset but does not remove it.} We write each key as the offset plus the part specific to its token, $k_t = c + r_t$, where $c$ is the mean key and $r_t$ averages to zero. Because $r_t$ averages to zero, the average energy of a key splits exactly into the two parts:
\begin{equation}\label{eq:energy}
  \mathbb{E}_t \|k_t\|^2 = \|c\|^2 + \mathbb{E}_t \|r_t\|^2 .
\end{equation}
The quantizer has to cover the full key, offset included, but only $r_t$ distinguishes one token from another: subtracting $c$ from every key lowers every attention score by the same amount, $q^\top c$, which the softmax ignores. A Hadamard rotation does not help here. It keeps the length of every vector, so after rotation the offset is spread evenly across all channels instead of sitting in a few, and its share of the energy stays exactly the same. Every format in Table~\ref{tab:formats} sets its step size from the size of the key, so its error grows with that size.

\paragraph{Why the offset inflates the error.} Consider a quantizer that normalizes each key and rounds its direction after a random rotation, as in the analysis of TurboQuant \citep{zandieh2026turboquant}. A random rotation makes the rotated direction of any key uniformly distributed on the sphere. As a result, the expected squared error of the rounded direction is a constant $\epsilon$ that depends only on the bit width and the dimension, not on the key. Scaling back by the stored norm, the expected squared error of the key is $\epsilon \|k_t\|^2$, and averaged over tokens it is $\epsilon\, \mathbb{E}_t \|k_t\|^2$. If the quantizer is instead given the remainder $r_t$, and $c$ is added back exactly afterwards, the error becomes $\epsilon\, \mathbb{E}_t \|r_t\|^2$. Let $\rho = \|c\|^2 / \mathbb{E}_t \|k_t\|^2$ be the offset's share of the key energy. By Equation~\ref{eq:energy}, $\mathbb{E}_t \|r_t\|^2 = (1-\rho)\, \mathbb{E}_t \|k_t\|^2$, so removing the offset cuts the expected squared error by a factor of $1/(1-\rho)$. Formats that set their step size from the largest element, such as int4 and q4\_0, behave the same way, because after a rotation the largest element of a key grows in proportion to its norm. For example, if the offset holds 70\% of the energy, removing it cuts the squared error by about 3.3$\times$. The formats we study use a fixed Hadamard rotation rather than a random one, so we measure the actual reduction directly in Section~\ref{sec:prepost}. In contrast, RaBitQ \citep{gao2024rabitq} quantizes keys after a random rotation, and for it we find that removing the offset cuts key error by $1/(1-\rho)$ to within 18\% on every model we test (Appendix~\ref{sec:rbqapp}).

\paragraph{From key error to attention scores.} Key error matters only through the attention scores it changes. A quantized key shifts each score $q^\top k_t$ by noise whose variance is proportional to the key error, so removing the offset lowers this noise by the same factor $(1-\rho)$. The softmax then loses attention exponentially in the noise variance: the odds of the attended token shrink by about $e^{\sigma^2/2}$, where $\sigma$ is the standard deviation of the score noise, so one layer whose $\sigma$ is well above one logit can erase its attention pattern, whereas noise below one logit costs a small factor in each head. Because $\sigma$ also depends on the query and key norms of each layer, $\rho$ alone does not determine which models a format damages; instead, it determines how much removing the offset helps.

\paragraph{How large is the offset?} Appendix Table~\ref{tab:census} reports $\rho$ for each model, measured before RoPE and taken as the median over heads. It ranges from 0.53 to 0.78, so the offset holds more than half of the key energy in every model in that table, and removing it would cut squared error by 2--4.5$\times$. Figure~\ref{fig:rho} shows $\rho$ for every layer and KV head: the offset is large in nearly every head of the standard-attention models, and small throughout the hybrid Qwen3.5-9B. Table~\ref{tab:prepost} confirms an effect of this size for TurboQuant's fixed Hadamard rotation: removing the offset before RoPE cuts its key error on WikiText-2 from 5.4\% to 2.2\%.

\section{\pk: Pre-RoPE Offset Removal}\label{sec:method}
Section~\ref{sec:offset} shows that the offset holds more than half of the key energy, and that a rotation cannot remove it. A natural fix is to subtract a mean key before quantizing, as SageAttention \citep{zhang2025sage} does. However, in the formats we study, the key is quantized after the rotary position embedding (RoPE) has been applied, and RoPE changes the offset at every position. In this section, we first explain why a mean taken after RoPE removes only part of the offset (Section~\ref{sec:postrope}). We then describe \pk{}, which removes the offset before RoPE and adds it back exactly (Section~\ref{sec:prokv}), and how it estimates the offset inside an engine (Section~\ref{sec:estimate}). Finally, we measure how much removing the offset before RoPE matters in this setting (Section~\ref{sec:prepost}), test whether the prompt mean can replace a mean calibrated offline (Section~\ref{sec:calib}), and describe our implementation (Section~\ref{sec:kernel}).

\subsection{Why a Post-RoPE Mean Falls Short}\label{sec:postrope}
\paragraph{RoPE rotates each key by its position.} RoPE \citep{su2021roformer} splits each key into pairs of channels and rotates every pair by an angle that grows with the token's position $t$. We write this as a rotation matrix $R_t$, so the key that reaches the cache is $R_t k_t$. Each pair rotates at its own speed: some pairs complete a full turn every few tokens, while others barely move over thousands of tokens.

\paragraph{RoPE turns one offset into many.} Before RoPE, every key carries the same offset $c$ (Section~\ref{sec:offset}). After RoPE, the key at position $t$ becomes
\begin{equation}\label{eq:rope}
  R_t k_t = R_t c + R_t r_t .
\end{equation}
The offset is now $R_t c$, which points in a different direction at every position. A mean taken after RoPE averages these rotated copies, and in the fast-rotating pairs they point in all directions and largely cancel. As a result, the post-RoPE mean captures only the slow-rotating part of the offset, and the rest stays in every key. PatternKV \citep{zhang2026patternkv} observes the resulting drift directly: post-RoPE keys move gradually along the sequence, and in a model that uses ALiBi instead of RoPE the drift disappears, which its authors attribute largely to RoPE.

\subsection{Removing the Offset Before RoPE and Adding It Back}\label{sec:prokv}
\pk{} removes the offset where it is still a single vector, before RoPE, and handles the rotation explicitly. It keeps one mean key $c$, computed before RoPE, for each layer and KV head. When a new key arrives at position $t$, \pk{}
\begin{enumerate}
  \item rotates the mean to the key's position, giving $R_t c$, the exact offset this key carries (Equation~\ref{eq:rope});
  \item subtracts it, and passes the remainder $R_t k_t - R_t c = R_t r_t$ to the format's own quantizer, unchanged;
  \item after the format dequantizes the remainder, adds $R_t c$ back before attention is computed.
\end{enumerate}
This add-back is necessary. SageAttention can discard its mean, because subtracting the same vector from every key lowers every attention score by the same amount, and the softmax is unaffected by such a shift. The rotated offset $R_t c$, however, differs from token to token, so discarding it would lower each token's score by a different amount and change which tokens the model attends to.

The cache stores the same codes, scales and norms as before, in the same layout, and the only new state is $c$ itself. Because the add-back is exact, attention sees the original key up to the quantization error of the remainder, and the remainder no longer carries the offset's 53--78\% share of the energy (Appendix Table~\ref{tab:census}).

\subsection{Estimating the Offset During Prefill}\label{sec:estimate}
\pk{} needs $c$ before it writes the first key, but an engine cannot wait for the whole sequence to compute a mean. Engines already process long prompts in chunks during prefill, and vLLM's default chunk is 8{,}192 tokens. \pk{} therefore computes $c$ from the first chunk of each request (or from the whole prompt, if it is shorter), and keeps it fixed for the rest of the request, including every generated token. Because vLLM's attention layer receives keys after RoPE, we recover the pre-RoPE keys of the first chunk by applying the inverse rotation with the engine's own RoPE code, average them, and round $c$ to 16 bits.

The memory cost is one 16-bit vector per layer and KV head, for each request. On Llama-3.1-8B (32 layers, 8 KV heads, 128 channels per head), this is 64\,KiB per request, the same as the 16-bit keys of a single token. \pk{} needs no training, no calibration data, and no buffering of tokens in 16-bit precision.

As a result, a single mean, estimated at the start of the prompt, is applied at every later position, up to hundreds of thousands of tokens away. This is the setting in which we compare removing the offset before and after RoPE.

\subsection{Pre- vs.\ Post-RoPE Removal}\label{sec:prepost}
We first compare removing the mean before RoPE with removing it after. Table~\ref{tab:prepost} measures key error on WikiText-2 \citep{merity2017wikitext}, on GSM8K problems with their worked solutions, and on RULER multi-key prompts, replacing \pk{}'s mean with the post-RoPE mean of the same first chunk. We find that the post-RoPE mean leaves about twice the error of \pk{} on every kind of text. Moreover, the gap grows with context length: on Llama-3.1-8B at 128K tokens, the post-RoPE mean barely helps (key error 4.3\% against 4.6\% with no mean, on one WikiText-2 window), while \pk{} cuts the error to 1.3\%. On Gemma-4-12B, the post-RoPE mean is worse than no mean at all (Appendix Table~\ref{tab:offdiag}).

The reason is that fixing the mean affects the two very differently. Compared with a mean over the whole window, fixing it after the first chunk costs \pk{} at most 8\% more error. In contrast, it costs the post-RoPE mean 7--15\% at 32K and 29\% at 128K (Appendix Table~\ref{tab:offdiag}), because the rotated offsets it averaged in the first chunk no longer match those at later positions.

\begin{table}[t]\centering\small
\caption{Key Error After Removing Each Mean. Relative squared error (\%, lower is better) of keys quantized with TurboQuant's 3-bit key quantizer, measured after the first 8{,}192 tokens of 32K-token windows, averaged over seven models; per-model results are in Appendix Table~\ref{tab:keyerr}. Bold: lowest in each row.}\label{tab:prepost}
\setlength{\tabcolsep}{4pt}\begin{tabular}{lcccc}\toprule
Evaluated On & \begin{tabular}[c]{@{}c@{}}No\\Mean\end{tabular} & \begin{tabular}[c]{@{}c@{}}Post-RoPE\\Mean\end{tabular} & \begin{tabular}[c]{@{}c@{}}Calibrated on\\WikiText-2\end{tabular} & \pk{}\\\midrule
WikiText-2 & 5.4 & 4.0 & \textbf{2.1} & 2.2\\
GSM8K & 5.5 & 4.0 & 2.2 & \textbf{1.9}\\
Multi-Key & 6.0 & 3.9 & 2.6 & \textbf{1.6}\\\bottomrule
\end{tabular}\end{table}

\subsection{Do We Need Calibration?}\label{sec:calib}
We calibrate a pre-RoPE mean offline on 131K tokens of WikiText-2 and compare it with \pk{}'s mean from the prompt (Table~\ref{tab:prepost}). We find that the prompt mean comes within 2\% of the calibrated mean on WikiText-2, the text the calibrated mean came from, and is better on every other text we test. On GSM8K, the calibrated mean leaves 15\% more error than \pk{}, and on multi-key prompts 59\% more. All the while, \pk{} needs no model-specific calibration data and nothing prepared in advance: it computes its mean online, from the first chunk of each request. Section~\ref{sec:ablation} will test whether these differences in key error change accuracy.

\subsection{Implementation}\label{sec:kernel}
We implement \pk{} in two places. First, we write PyTorch reimplementations of all three formats, which reproduce each format's quantization (Appendix~\ref{sec:checks}). They let us run all three formats, including llama.cpp's q4\_0, in one harness, and change which layers and which mean \pk{} uses for our ablations. Most of our experiments use them. Second, to check that \pk{} fits inside a real engine without changing its cache format, we build a prototype kernel in vLLM for its TurboQuant and int4 formats. We use it for AIME, where each answer takes thousands of generated tokens. With \pk{} switched off, the patched engine produces outputs identical to stock vLLM. With \pk{} switched on, it agrees with our reimplementation: next-token predictions match, and GSM8K accuracy is 79.5\% vs.\ 78.9\% for TurboQuant and 78.9\% vs.\ 80.4\% for int4 (Appendix~\ref{sec:checks}).
\section{Experiments}\label{sec:exp}
\subsection{Setup}\label{sec:setup}
\paragraph{Models and tasks.} We evaluate Qwen2.5-7B, Qwen3-4B, Llama-3.1-8B, GLM-4.6V-Flash, Ministral-3-8B and the hybrid Qwen3.5-9B, plus R1-Distill-Llama-8B and Phi-4-Reasoning for reasoning. We report GSM8K \citep{cobbe2021gsm8k} (5-shot, lm-evaluation-harness \citep{gao2024lmeval}), AIME 2024 and 2025 (60 problems), and six RULER tasks \citep{hsieh2024ruler} at each model's maximum context length (100 prompts each). Decoding is greedy, and 16-bit refers to each model's released precision (BF16 or FP16).

\paragraph{Formats and baselines.} We use the three formats of Section~\ref{sec:formats}. Throughout, TurboQuant without a qualifier refers to vLLM's k3v4 preset (3-bit keys, 4-bit values). We write \emph{TQ-All (k3v4)} when every layer is quantized, and \emph{TQ-Skip (k3v4)} for vLLM's default, which keeps the first two and last two layers in 16-bit precision and therefore fits 27\% fewer tokens. We apply \pk{} to TQ-All (k3v4), int4 and q4\_0, so that it never relies on the layer skip. On RULER, we also evaluate vLLM's 4-bit TurboQuant preset with every layer quantized, written \emph{TQ-All (4-Bit)}, which fits 12\% fewer tokens than k3v4. Every comparison is paired on the same prompts, with an exact McNemar test \citep{mcnemar1947}, or a sign test for tasks with partial credit.

\subsection{Short Context: GSM8K}\label{sec:gsm8k}
Table~\ref{tab:gsm8k} presents GSM8K accuracy. All three formats collapse Qwen2.5-7B to 0\%, and TQ-All (k3v4) drops Qwen3-4B from 85.4\% to 48.4\%. \pk{} restores both to near 16-bit accuracy, and matches TQ-Skip (k3v4) while quantizing every layer (82.9\% against 81.5\% on Qwen3-4B). In contrast, where a format does not break the model, as with int4 on Llama-3.1-8B, \pk{} leaves accuracy unchanged. These results suggest that the collapses are caused by the offset rather than by the bit width.

\begin{table}[t]\centering\small
\caption{GSM8K Strict Accuracy (\%), in our reimplementations. Bold: \pk{} significantly better than the same format without it ($p<.05$).}\label{tab:gsm8k}
\setlength{\tabcolsep}{3pt}\begin{tabular}{lccc}\toprule
Method & \begin{tabular}[c]{@{}c@{}}Qwen2.5-\\7B\end{tabular} & Qwen3-4B & \begin{tabular}[c]{@{}c@{}}Llama-3.1-\\8B\end{tabular}\\\midrule
16-bit & 80.2 & 85.4 & 71.3\\\midrule
TQ-All (k3v4) & 0.0 & 48.4 & 61.6\\
TQ-Skip (k3v4) & 79.2 & 81.5 & 62.7\\
TQ-All (k3v4) + \pk{} & \textbf{78.9} & \textbf{82.9} & \textbf{64.6}\\\midrule
int4 & 0.0 & 83.1 & 69.4\\
int4 + \pk{} & \textbf{80.4} & 84.2 & 69.7\\\midrule
q4\_0 & 0.0 & 84.2 & 69.1\\
q4\_0 + \pk{} & \textbf{80.3} & 83.9 & 71.4\\\bottomrule
\end{tabular}\end{table}

\subsection{Reasoning: AIME}\label{sec:aime}
Short prompts leave little room for errors to accumulate, whereas reasoning models generate thousands of tokens from their own cache. Table~\ref{tab:aime} reports AIME accuracy in vLLM. TQ-All (k3v4) collapses Qwen3-4B from 41 to 1 of 60 problems, and \pk{} restores it to 38, three problems below 16-bit precision and not significantly different from it. TQ-Skip (k3v4) reaches 33. In contrast, neither format significantly damages R1-Distill-Llama-8B or Phi-4-Reasoning, and \pk{} leaves both unchanged.

\begin{table}[t]\centering\small
\caption{AIME 2024 and 2025 Combined (Problems Solved, of 60), in vLLM. \pk{} rows use our vLLM prototype. Bold: \pk{} significantly better than the same format without it ($p<.05$).}\label{tab:aime}
\setlength{\tabcolsep}{2.5pt}\begin{tabular}{lccc}\toprule
Method & Qwen3-4B & \begin{tabular}[c]{@{}c@{}}R1-Distill-\\Llama-8B\end{tabular} & \begin{tabular}[c]{@{}c@{}}Phi-4-\\Reasoning\end{tabular}\\\midrule
16-bit & 41 & 22 & 38\\\midrule
TQ-All (k3v4) & 1 & 16 & 32\\
TQ-Skip (k3v4) & 33 & 16 & 32\\
TQ-All (k3v4) + \pk{} & \textbf{38} & 15 & 35\\\midrule
int4 & 36 & 17 & 36\\
int4 + \pk{} & 37 & 21 & 40\\\bottomrule
\end{tabular}\end{table}

\subsection{Long Context: RULER}\label{sec:maxctx}
Finally, we test the hardest setting for \pk{}, in which one offset estimated at the start of the prompt is used across up to 256K tokens. Table~\ref{tab:maxctx} presents multi-key retrieval at each model's maximum context, and Appendix Table~\ref{tab:rulerfull} gives all six RULER tasks. Under k3v4 and int4, \pk{} significantly raises accuracy in 26 of the 72 settings and does not significantly lower it in any. In particular, with every layer quantized, it matches or beats TQ-Skip (k3v4) on multi-key retrieval on every model. Moreover, these rescues are not specific to models with a learned key bias: Qwen3-4B and Llama-3.1-8B have none, and \pk{} still raises them (Appendix~\ref{sec:biasapp}). However, \pk{} does not fix every loss. With int4 at 256K tokens, Ministral-3-8B stays at 57\% against 70\% in 16-bit, which suggests that this loss has a cause other than the offset.

A simpler alternative to \pk{} is to spend one more bit on each key, as vLLM's 4-bit TurboQuant preset does. However, we find that the extra bit does not prevent the collapses. TQ-All (4-Bit) still drops Qwen2.5-7B to 0\% on multi-key retrieval, and \pk{} restores it to 82\%. \pk{} also raises TQ-All (4-Bit) by 17 to 22 points on Qwen3-4B, Llama-3.1-8B and GLM-4.6V-Flash. Across all six tasks, \pk{} raises TQ-All (4-Bit) in 10 of the 36 settings and lowers it in one (paired tests, $p<.05$). Moreover, k3v4 with \pk{} matches TQ-All (4-Bit) while storing one bit less per key element: of the 36 settings, it is more accurate in 8, less accurate in 3, and on par in the other 25.

\begin{figure}[t]\centering
\begin{tikzpicture}
\begin{axis}[name=top, xticklabels={}, width=\columnwidth, height=3.6cm, ymin=0, ymax=4.9, xmin=-1, xmax=36, title={Qwen3-4B (32K)}, title style={font=\small, yshift=-1ex}, ylabel={$\sigma$ (Logits)}, label style={font=\small}, tick label style={font=\footnotesize}, ytick={0,1,2,3,4}, legend style={font=\footnotesize, draw=none, fill=white, fill opacity=0.85, text opacity=1, at={(0.98,0.95)}, anchor=north east, legend columns=1}]
\addplot[blue!70!black, mark=*, mark size=1pt] coordinates {(0,4.354) (1,0.831) (2,0.525) (3,0.529) (4,1.183) (5,1.651) (6,0.776) (7,0.525) (8,1.175) (9,0.547) (10,1.010) (11,0.935) (12,0.813) (13,0.527) (14,0.690) (15,0.486) (16,0.553) (17,0.482) (18,0.528) (19,0.547) (20,0.535) (21,0.583) (22,0.562) (23,0.622) (24,0.493) (25,0.651) (26,0.552) (27,0.555) (28,0.665) (29,0.500) (30,0.735) (31,0.503) (32,0.577) (33,0.443) (34,0.667) (35,1.070)};
\addplot[orange!85!black, mark=square*, mark size=1pt] coordinates {(0,0.876) (1,0.253) (2,0.255) (3,0.296) (4,0.323) (5,0.500) (6,0.250) (7,0.335) (8,0.344) (9,0.364) (10,0.314) (11,0.362) (12,0.365) (13,0.378) (14,0.278) (15,0.294) (16,0.279) (17,0.312) (18,0.315) (19,0.343) (20,0.408) (21,0.385) (22,0.350) (23,0.379) (24,0.372) (25,0.366) (26,0.353) (27,0.311) (28,0.385) (29,0.375) (30,0.377) (31,0.336) (32,0.318) (33,0.341) (34,0.363) (35,0.344)};
\addplot[gray, dashed, domain=-1:36, samples=2] {1};
\node[font=\scriptsize, anchor=west] at (axis cs:0.8,4.35) {4.35};
\node[font=\scriptsize, text=gray, anchor=south east] at (axis cs:35.5,1) {1 logit};
\legend{TQ-All (k3v4), TQ-All (k3v4) + \pk{}}
\end{axis}
\begin{axis}[at={(top.south west)}, anchor=north west, yshift=-0.75cm, xlabel={Layer}, legend entries={}, width=\columnwidth, height=3.6cm, ymin=0, ymax=4.9, xmin=-1, xmax=36, title={Llama-3.1-8B (128K)}, title style={font=\small, yshift=-1ex}, ylabel={$\sigma$ (Logits)}, label style={font=\small}, tick label style={font=\footnotesize}, ytick={0,1,2,3,4}, legend style={font=\footnotesize, draw=none, at={(0.98,0.95)}, anchor=north east, legend columns=2}]
\addplot[blue!70!black, mark=*, mark size=1pt] coordinates {(0,0.371) (1,0.695) (2,0.702) (3,0.658) (4,0.622) (5,0.660) (6,0.628) (7,0.559) (8,0.570) (9,0.545) (10,0.561) (11,0.502) (12,0.564) (13,0.601) (14,0.594) (15,0.707) (16,0.673) (17,0.609) (18,0.599) (19,0.573) (20,0.582) (21,0.625) (22,0.627) (23,0.628) (24,0.666) (25,0.704) (26,0.704) (27,0.663) (28,0.634) (29,0.631) (30,0.647) (31,0.675)};
\addplot[orange!85!black, mark=square*, mark size=1pt] coordinates {(0,0.156) (1,0.193) (2,0.352) (3,0.214) (4,0.216) (5,0.307) (6,0.235) (7,0.213) (8,0.254) (9,0.230) (10,0.284) (11,0.241) (12,0.237) (13,0.353) (14,0.331) (15,0.382) (16,0.358) (17,0.314) (18,0.291) (19,0.265) (20,0.293) (21,0.300) (22,0.356) (23,0.341) (24,0.363) (25,0.363) (26,0.368) (27,0.362) (28,0.302) (29,0.269) (30,0.348) (31,0.283)};
\addplot[gray, dashed, domain=-1:36, samples=2] {1};
\node[font=\scriptsize, text=gray, anchor=south east] at (axis cs:35.5,1) {1 logit};
\end{axis}
\end{tikzpicture}
\caption{Score Noise ($\sigma$, Logits) in Each Layer Under TQ-All (k3v4), With and Without \pk{}, on multi-key prompts (25 prompts, last 16 query positions). Qwen3-4B has one layer above 4 logits; Llama-3.1-8B stays below 1 logit (dashed line) in every layer.}\label{fig:sigma}
\end{figure}
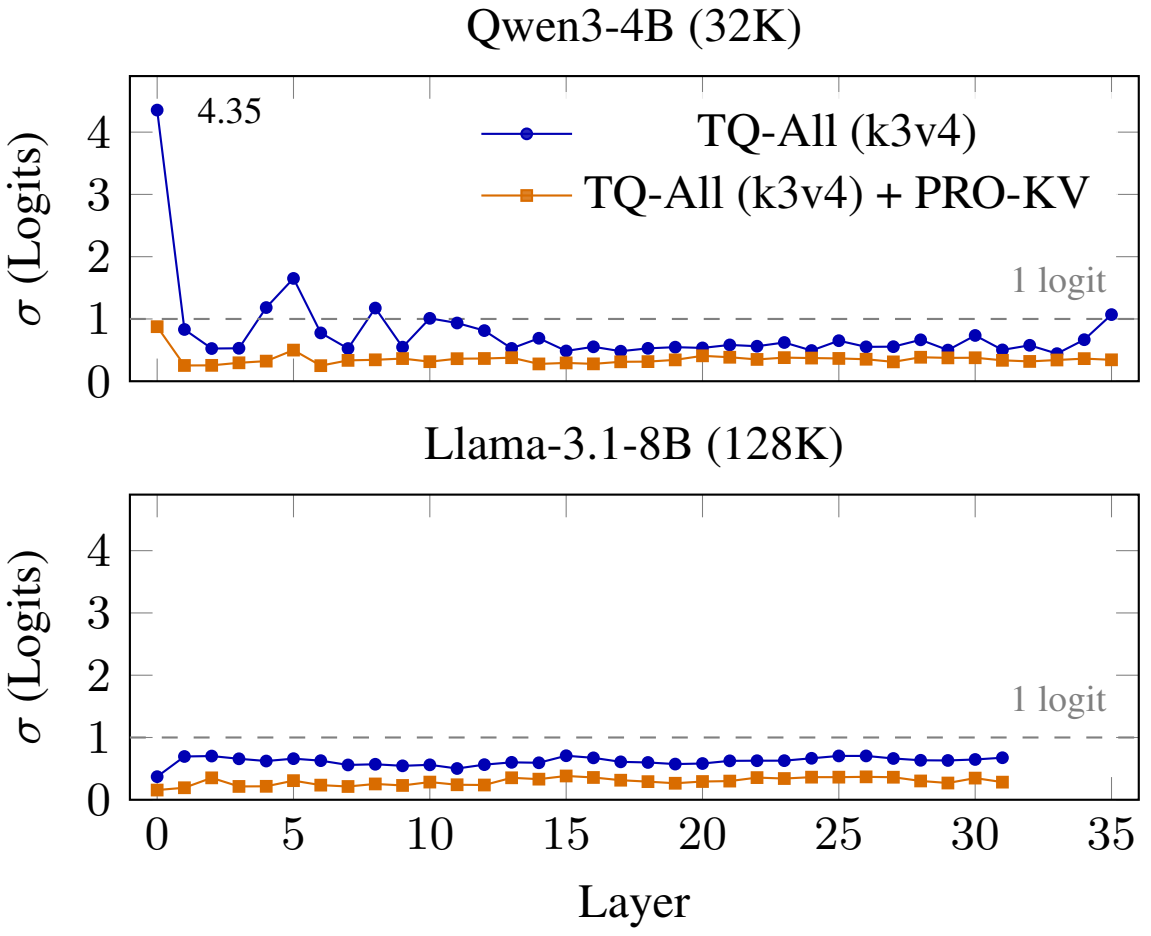

\paragraph{Why some models collapse and others degrade.} Figure~\ref{fig:rho} shows a large offset in nearly every layer of both Qwen3-4B and Llama-3.1-8B, and Llama-3.1-8B has the larger share ($\rho = 0.73$ against 0.67). Yet TQ-All (k3v4) collapses Qwen3-4B on multi-key retrieval from 97\% to 0\%, while it lowers Llama-3.1-8B from 68\% to 26\%. We find that the difference lies in where the score noise $\sigma$ of Section~\ref{sec:offset} sits. Figure~\ref{fig:sigma} measures $\sigma$ in every layer: Qwen3-4B has one layer with very large noise, whereas Llama-3.1-8B has moderate noise in every layer.

On Qwen3-4B, the first layer has $\sigma = 4.35$ logits, and the highest-scoring key stays the same for only 10\% of queries. \pk{} lowers $\sigma$ to 0.88 logits and raises this share to 48\%. As a result, applying \pk{} to the first layer alone recovers Qwen3-4B from 0\% to 91\%, against 92\% when it is applied to every layer (Appendix Table~\ref{tab:layerabl}). This is also why vLLM's layer skip works on Qwen3-4B: keeping the first two and last two layers in 16-bit precision reaches 94\% (Table~\ref{tab:maxctx}).

In contrast, no layer of Llama-3.1-8B stands out. At 128K tokens, its largest $\sigma$ is 0.71 logits, and \pk{} lowers it to 0.38, so the variance falls to 0.29 of its value, close to the $1-\rho = 0.27$ that Section~\ref{sec:offset} predicts. The loss is instead spread over many heads: among retrieval heads, which put at least 10\% of their weight on the needle, 20\% lose more than half of that weight, against 5\% with \pk{}. As a result, protecting a few layers is not enough. The layer skip reaches only 33\%, \pk{} on the first and last layers alone reaches 26\%, and only \pk{} on every layer raises Llama-3.1-8B, to 48\%.

\begin{table*}[t]\centering\small
\caption{Multi-Key Retrieval (RULER, 100 Prompts) at Each Model's Maximum Context Length, in our reimplementations; 16-bit and TQ-Skip (k3v4) rows are in vLLM, except Ministral-3-8B's TQ-Skip (k3v4), which is in our reimplementation. Bold: \pk{} significantly better than the same format without it ($p<.05$). All six RULER tasks are in Appendix Table~\ref{tab:rulerfull}.}\label{tab:maxctx}
\begin{tabular}{lcccccc}\toprule
 & Qwen2.5-7B & Qwen3-4B & Llama-3.1-8B & GLM-4.6V-Flash & Ministral-3-8B & Qwen3.5-9B\\
Method & (32K) & (32K) & (128K) & (128K) & (256K) & (256K)\\\midrule
16-bit & 83 & 97 & 68 & 84 & 70 & 100\\\midrule
TQ-All (k3v4) & 0 & 0 & 26 & 18 & 29 & 99\\
TQ-Skip (k3v4) & 71 & 94 & 33 & 22 & 34 & 99\\
TQ-All (k3v4) + \pk{} & \textbf{81} & \textbf{92} & \textbf{48} & \textbf{78} & \textbf{49} & 99\\\midrule
TQ-All (4-Bit) & 0 & 77 & 45 & 66 & 58 & 100\\
TQ-All (4-Bit) + \pk{} & \textbf{82} & \textbf{94} & \textbf{67} & \textbf{87} & 63 & 100\\\midrule
int4 & 0 & 95 & 48 & 67 & 56 & 100\\
int4 + \pk{} & \textbf{82} & 97 & 53 & \textbf{84} & 57 & 100\\\bottomrule
\end{tabular}\end{table*}

\subsection{Pre-RoPE, Post-RoPE, or Calibrated?}\label{sec:ablation}
Section~\ref{sec:method} found that a post-RoPE mean leaves about twice the key error of \pk{} (Section~\ref{sec:prepost}), and that a mean calibrated offline on WikiText-2 leaves more error than \pk{}'s prompt mean on every other text we test (Section~\ref{sec:calib}). We test whether these gaps change accuracy by replacing \pk{}'s mean with each alternative, stored and subtracted the same way, on every multi-key cell where \pk{} significantly rescues k3v4 or int4 (Table~\ref{tab:ablation}).

The post-RoPE mean recovers most cells, but not the two hardest. With TQ-All (k3v4) on Qwen2.5-7B, it reaches 11\% against 81\% for \pk{}, and on Llama-3.1-8B at 128K tokens it falls below k3v4 alone, because one post-RoPE mean cannot follow an offset that RoPE rotates to a different angle at every position. The calibrated mean never significantly beats \pk{}, and it falls behind on Llama-3.1-8B at 128K tokens (31\% against 48\%). Appendix~\ref{sec:ablapp} repeats both comparisons under TQ-All (4-Bit), the post-RoPE comparison on GSM8K and the calibrated comparison on AIME, and no alternative is significantly better than \pk{} in any of them. As a result, \pk{} matches or beats a calibrated mean everywhere we test, without any calibration data.

Finally, \pk{} does not need its full 8{,}192-token chunk. A mean from only the first 256 tokens never differs significantly from the default (Appendix Table~\ref{tab:caps}). On AIME, \pk{}'s mean comes from prompts as short as 36 tokens, and it still matches a mean calibrated on 131K tokens.

\begin{table*}[t]\centering\small
\caption{Multi-Key Accuracy (\%) With Each Mean, on every cell where \pk{} significantly rescues k3v4 or int4 in Table~\ref{tab:maxctx} (100 prompts), in our reimplementations. Every mean is subtracted before quantizing and stored the same way. $^\dagger$: significantly below \pk{} ($p<.05$); no alternative is ever significantly better than \pk{}.}\label{tab:ablation}
\begin{tabular}{lccccccc}\toprule
 & \multicolumn{2}{c}{Qwen2.5-7B} & Qwen3-4B & Llama-3.1-8B & \multicolumn{2}{c}{GLM-4.6V-Flash} & Ministral-3-8B\\
 & \multicolumn{2}{c}{(32K)} & (32K) & (128K) & \multicolumn{2}{c}{(128K)} & (256K)\\
\cmidrule(lr){2-3}\cmidrule(lr){6-7}
Method & TQ-All (k3v4) & int4 & TQ-All (k3v4) & TQ-All (k3v4) & TQ-All (k3v4) & int4 & TQ-All (k3v4)\\\midrule
Alone & 0 & 0 & 0 & 26 & 18 & 67 & 29\\
+ Post-RoPE & 11$^\dagger$ & 81 & 89 & 15$^\dagger$ & 76 & 84 & 42\\
+ Calibrated & 82 & 83 & 94 & 31$^\dagger$ & 74 & 74$^\dagger$ & 50\\
+ \pk{} & 81 & 82 & 92 & 48 & 78 & 84 & 49\\\bottomrule
\end{tabular}\end{table*}

\section{Related Work}
\paragraph{Removing the offset.} That keys share a large common component is not new: SageAttention \citep{zhang2025sage} describes each key as ``a large bias shared by all tokens, plus a small token-wise signal'', and subtracts the mean key before quantizing keys to 8 bits. Several KV cache methods also subtract a mean, each as one step of a larger pipeline. For example, NSNQuant \citep{son2025nsnquant} does so before RoPE, over 64-token chunks matched to a codebook, and OptR \citep{yun2026optr} after RoPE, calibrated offline and paired with learned rotations. \pk{} instead removes one pre-RoPE mean per KV head from the formats engines already ship, without buffering tokens, calibration data or a change to the cache layout.
CarrierKV \citep{luo2026carrierkv} independently proposes the same correction as \pk{}. It estimates one pre-RoPE mean per KV head from the prompt, subtracts it before quantization, and adds its contribution back to each attention score by position, leaving the cache format unchanged. CarrierKV averages up to 512 prompt tokens and skips the first, whereas \pk{} averages the whole first prefill chunk of up to 8{,}192 tokens. CarrierKV builds an edge accelerator for NVFP4 around this idea, and also applies it to TurboQuant in software, where it reports perplexity. In contrast, we study the formats that vLLM and llama.cpp ship. We measure where they lose task accuracy, at contexts of up to 256K tokens, and show how the damage is distributed across layers. We also compare the prompt mean with post-RoPE and calibrated means, and implement the correction in vLLM for GPUs. We leave a direct comparison of the two estimators to future work.

\paragraph{KV cache quantization.} Engines ship token-wise formats such as vLLM's int4, llama.cpp's q4\_0 and TurboQuant \citep{zandieh2026turboquant}. KIVI \citep{liu2024kivi} and KVQuant \citep{hooper2024kvquant} quantize keys per channel, OScaR \citep{su2026oscar} keeps recent tokens in 16-bit precision until a group fills, and CommVQ \citep{li2025commvq} and NSNQuant \citep{son2025nsnquant} match keys to codebooks. QuaRot \citep{ashkboos2024quarot} and SpinQuant \citep{liu2025spinquant} rotate the KV cache to spread outliers across channels, as QuIP\# \citep{tseng2024quip} does for weights. RaBitQ \citep{gao2024rabitq,gao2025multibit} also quantizes each vector after a random rotation, and \citet{gao2026revisiting} evaluate it as a KV cache quantizer against TurboQuant on long-context retrieval and generation; we apply \pk{} to it in Appendix~\ref{sec:rbqapp}. \pk{} is complementary to all of these: it changes what is quantized, not how, and leaves the format's codes, scales and layout unchanged.

\paragraph{Where the statistics come from.} Many methods estimate a key statistic offline from calibration data, such as KVQuant's scales and zero points and the key means of OptR \citep{yun2026optr} and NOVA-KV \citep{fernandez2026novakv}. Others compute it online: KIVI and NSNQuant over small groups of tokens, and SageAttention over all tokens inside its attention kernel. KVQuant also reports that online and offline per-channel key scales and zero points give similar perplexity on in-domain text. Closest to \pk{}, two methods compute their statistic once per request from the prefill: InnerQ \citep{tayaranian2026innerq} a per-channel key scale, and PatternKV a set of post-RoPE key patterns, the nearest of which it subtracts from each key while storing a per-token pattern index. \pk{} estimates one mean rather than a scale or a set of patterns, from the first prefill chunk and before RoPE.

\paragraph{Pre- vs.\ post-RoPE statistics.} KVQuant quantizes keys per channel before RoPE, and reports lower perplexity than after RoPE (6.23 against 7.05 on 3-bit LLaMA-7B). ReQAT \citep{lee2026reqat} calibrates a pre-RoPE scaling and a post-RoPE shift on calibration data before quantization-aware training, and notes that fixed smoothing or shifting strategies fail to adapt to oscillating token statistics. \pk{} needs no training and removes the offset before RoPE. NSNQuant \citep{son2025nsnquant} also compares removing its mean before and after RoPE and finds only a small perplexity gap (5.29 against 5.33 on LLaMA2-7B), which it attributes to the tokens of each 64-token chunk sharing similar rotation angles. \pk{} applies one mean to every later position, where the angles differ entirely.

\section{Limitations and Conclusion}\label{sec:limits}
\paragraph{Limitations.} \pk{} removes one cause of accuracy loss, and some losses remain. On multi-key retrieval at the longest contexts, TQ-All (k3v4) with \pk{} leaves Llama-3.1-8B at 48\% against 68\% in 16-bit, and Ministral-3-8B at 49\% against 70\%. On Ministral-3-8B, one more key bit helps more than removing the offset: TQ-All (4-Bit) reaches 58\%. \pk{} also lowers TQ-All (4-Bit) on one task, GLM-4.6V-Flash common-words extraction (61.4\% to 56.1\%). Because \pk{} fixes its mean after the first chunk, a mean calibrated offline gives lower next-token KL on Phi-4-Reasoning and on Qwen3-4B past 8K generated tokens, although this costs no AIME accuracy (Appendix~\ref{sec:klapp}). Our vLLM prototype covers TurboQuant and int4, requires prefix caching to be off, and slows decoding by a median of 1.04 times for k3v4 and 1.06 times for int4 across five workloads (at most 1.06 and 1.23 times). Finally, AIME has only 60 problems, so small differences between formats are not significant. Appendix~\ref{sec:limapp} lists each remaining loss with its numbers.

\paragraph{Conclusion.} We find that the token-wise KV cache formats engines ship share one weakness: every key carries a large offset that the quantizer spends its range on. Removing it after RoPE leaves much of it in place, because RoPE turns one offset into a different vector at every position. \pk{} removes it before RoPE and adds it back exactly, using one mean per request estimated from the first prefill chunk, with no training, calibration or change to the cache format. It restores near-16-bit accuracy wherever TurboQuant, int4 and q4\_0 collapse a model, recovers about half of the loss where they degrade it at the longest contexts, matches or beats vLLM's layer skip on multi-key retrieval with every layer quantized, and matches a mean calibrated offline without any calibration data.

\section*{Impact Statement}
This paper presents work whose goal is to advance the field of Machine Learning. Our method makes the KV cache formats that inference engines already ship more accurate at low bit widths, which can lower the memory and energy needed to serve language models. There are many potential societal consequences of our work, none which we feel must be specifically highlighted here.

\section*{AI Disclosure Statement}
We used an AI coding assistant based on a large language model extensively throughout this project. We set the research direction, chose every experiment, model and configuration, interpreted the results, and decided the paper's framing and structure. Under our direction, the assistant implemented our PyTorch reimplementations of the three formats, the evaluation scripts and the vLLM prototype, ran and monitored experiments, computed the analyses behind our tables and figures and generated the figures, searched and summarized related work, helped derive the analysis in Section~\ref{sec:offset}, and wrote first drafts of the text, which we rewrote and edited paragraph by paragraph. We verified the implementations against the reference engines (Appendix~\ref{sec:checks}), the derivations in Section~\ref{sec:offset}, and every reported number against the experiment logs, and we take full responsibility for the content.

\bibliography{refs}
\bibliographystyle{icml2027}

\newpage
\appendix
\onecolumn
\section{Full RULER Results}\label{sec:rulerfull}
\begin{table}[H]\centering\small
\caption{All Six RULER Tasks at Each Model's Maximum Context Length (100 Prompts per Task), in our reimplementations; 16-bit and TQ-Skip (k3v4) rows are in vLLM, except for Ministral-3-8B, whose TQ-Skip (k3v4) row and 16-bit cells other than Multi-Key are in our reimplementation, because at 256K vLLM's Ministral-3-8B produces degenerate output on every task except Multi-Key, even in 16-bit. Bold: \pk{} significantly better than the same format without it ($p<.05$). $^\dagger$: \pk{} significantly worse than the same format without it ($p<.05$).}\label{tab:rulerfull}
\setlength{\tabcolsep}{3pt}\begin{tabular}{llcccccc}\toprule
Model (Context) & Method & Multi-Key & Single Needle & Var.\ Tracking & HotpotQA & Freq.\ Words & Common Words\\\midrule
Qwen2.5-7B & 16-bit & 83 & 100 & 94.4 & 51 & 87.7 & 70.3\\
(32K) & TQ-All (k3v4) & 0 & 0 & 0.0 & 2 & 0.0 & 0.2\\
 & TQ-Skip (k3v4) & 71 & 97 & 92.6 & 51 & 88.3 & 65.0\\
 & TQ-All (k3v4) + \pk{} & \textbf{81} & \textbf{100} & \textbf{91.2} & \textbf{49} & \textbf{88.3} & \textbf{67.1}\\
 & TQ-All (4-Bit) & 0 & 0 & 0.0 & 4 & 2.3 & 6.0\\
 & TQ-All (4-Bit) + \pk{} & \textbf{82} & \textbf{99} & \textbf{94.4} & \textbf{52} & \textbf{87.3} & \textbf{69.3}\\
 & int4 & 0 & 0 & 0.0 & 1 & 0.3 & 0.0\\
 & int4 + \pk{} & \textbf{82} & \textbf{100} & \textbf{93.0} & \textbf{48} & \textbf{87.3} & \textbf{68.1}\\\midrule
Qwen3-4B & 16-bit & 97 & 100 & 95.6 & 52 & 93.3 & 64.6\\
(32K) & TQ-All (k3v4) & 0 & 15 & 35.8 & 31 & 53.3 & 3.4\\
 & TQ-Skip (k3v4) & 94 & 100 & 96.8 & 49 & 94.7 & 59.3\\
 & TQ-All (k3v4) + \pk{} & \textbf{92} & \textbf{100} & \textbf{94.0} & \textbf{48} & \textbf{93.3} & \textbf{51.3}\\
 & TQ-All (4-Bit) & 77 & 99 & 87.2 & 49 & 89.0 & 59.1\\
 & TQ-All (4-Bit) + \pk{} & \textbf{94} & 100 & \textbf{91.8} & 50 & 93.3 & 60.8\\
 & int4 & 95 & 100 & 97.0 & 44 & 93.0 & 62.5\\
 & int4 + \pk{} & 97 & 100 & 92.0 & 46 & 93.7 & 63.5\\\midrule
Llama-3.1-8B & 16-bit & 68 & 99 & 72.0 & 43 & 74.0 & 0.2\\
(128K) & TQ-All (k3v4) & 26 & 94 & 70.2 & 45 & 71.3 & 0.2\\
 & TQ-Skip (k3v4) & 33 & 97 & 73.0 & 42 & 72.3 & 0.3\\
 & TQ-All (k3v4) + \pk{} & \textbf{48} & 99 & 63.8 & 41 & 75.0 & 0.1\\
 & TQ-All (4-Bit) & 45 & 99 & 67.6 & 43 & 74.3 & 0.2\\
 & TQ-All (4-Bit) + \pk{} & \textbf{67} & 98 & 72.2 & 43 & 71.7 & 0.3\\
 & int4 & 48 & 97 & 65.8 & 45 & 76.0 & 0.3\\
 & int4 + \pk{} & 53 & 98 & 63.0 & 48 & 73.7 & 0.3\\\midrule
GLM-4.6V-Flash & 16-bit & 84 & 100 & 100 & 49 & 95.7 & 60.2\\
(128K) & TQ-All (k3v4) & 18 & 97 & 88.8 & 47 & 89.0 & 41.8\\
 & TQ-Skip (k3v4) & 22 & 99 & 86.4 & 42 & 86.3 & 44.8\\
 & TQ-All (k3v4) + \pk{} & \textbf{78} & 100 & \textbf{99.8} & 49 & \textbf{93.3} & \textbf{56.6}\\
 & TQ-All (4-Bit) & 66 & 100 & 99.2 & 48 & 95.0 & 61.4\\
 & TQ-All (4-Bit) + \pk{} & \textbf{87} & 100 & 100 & 46 & 95.7 & 56.1$^\dagger$\\
 & int4 & 67 & 100 & 99.6 & 48 & 95.7 & 52.9\\
 & int4 + \pk{} & \textbf{84} & 100 & 100 & 50 & 94.7 & \textbf{61.0}\\\midrule
Ministral-3-8B & 16-bit & 70 & 100 & 100 & 39 & 92.0 & 7.6\\
(256K) & TQ-All (k3v4) & 29 & 99 & 99.6 & 40 & 92.3 & 6.7\\
 & TQ-Skip (k3v4) & 34 & 99 & 99.6 & 41 & 92.0 & 5.9\\
 & TQ-All (k3v4) + \pk{} & \textbf{49} & 99 & 99.2 & 40 & 92.0 & 5.5\\
 & TQ-All (4-Bit) & 58 & 100 & 100 & 40 & 91.7 & 8.2\\
 & TQ-All (4-Bit) + \pk{} & 63 & 100 & 99.2 & 38 & 92.0 & 9.4\\
 & int4 & 56 & 99 & 100 & 40 & 91.7 & 7.8\\
 & int4 + \pk{} & 57 & 99 & 99.8 & 42 & 91.3 & 5.5\\\midrule
Qwen3.5-9B & 16-bit & 100 & 100 & 99.4 & 60 & 100 & 78.4\\
(256K) & TQ-All (k3v4) & 99 & 100 & 99.0 & 57 & 100 & 78.2\\
 & TQ-Skip (k3v4) & 99 & 100 & 98.6 & 58 & 100 & 78.2\\
 & TQ-All (k3v4) + \pk{} & 99 & 100 & 99.0 & 59 & 100 & 77.7\\
 & TQ-All (4-Bit) & 100 & 100 & 99.0 & 60 & 100 & 78.4\\
 & TQ-All (4-Bit) + \pk{} & 100 & 100 & 99.2 & 57 & 100 & 77.8\\
 & int4 & 100 & 100 & 98.0 & 60 & 100 & 78.5\\
 & int4 + \pk{} & 100 & 100 & 99.0 & 60 & 100 & 78.3\\\bottomrule
\end{tabular}\end{table}

Table~\ref{tab:rulerfull} reports all six RULER tasks for every model and format in Table~\ref{tab:maxctx}. Under k3v4 and int4, \pk{} significantly raises accuracy in 26 of the 72 settings, across multi-key retrieval, single-needle retrieval, variable tracking, HotpotQA, frequent words and common words, and it does not significantly lower accuracy in any of them. Under TQ-All (4-Bit), \pk{} raises accuracy in 10 of the 36 settings and lowers it in one (paired tests, $p<.05$). The hybrid Qwen3.5-9B, whose offset is small ($\rho = 0.25$), is not affected by either format.

\section{Per-Model Key Error}\label{sec:keyerrapp}
Table~\ref{tab:census} gives the offset share $\rho$ for each model, and Table~\ref{tab:keyerr} gives the per-model key error behind the averages in Table~\ref{tab:prepost}.

\begin{table}[H]\centering\small
\caption{Offset Census. Pre-RoPE share of key energy ($\rho$), median over heads.}\label{tab:census}
\begin{tabular}{lc}\toprule Model & $\rho$\\\midrule
GLM-4.6V-Flash & 0.78\\ Phi-4-Reasoning & 0.755\\ Llama-3.1-8B / R1-Distill-Llama-8B & 0.73\\ Qwen2.5-7B & 0.68\\ Qwen3-4B & 0.67\\ Ministral-3-8B & 0.64\\ Seed-OSS-36B & 0.63\\ Gemma-4-12B & 0.53\\\bottomrule
\end{tabular}\end{table}

\begin{table}[H]\centering\small
\caption{Per-Model Key Error. Relative squared error (\%, lower is better) of keys quantized with TurboQuant's 3-bit key quantizer, measured as in Table~\ref{tab:prepost}. None: no mean; Post: post-RoPE mean of the first chunk; Calib.: pre-RoPE mean calibrated on WikiText-2; \pk{}: pre-RoPE mean of the first chunk. Bold: lowest in each group. Our int4 and q4\_0 reimplementations show the same pattern: averaged over models, the calibrated mean leaves 0.98, 1.15 and 1.57 times \pk{}'s error with int4, and 0.98, 1.16 and 1.70 times with q4\_0 (six models, without Qwen3.5-9B), on WikiText-2, GSM8K and multi-key prompts.}\label{tab:keyerr}
\setlength{\tabcolsep}{4pt}\begin{tabular}{lcccc@{\hskip 10pt}cccc@{\hskip 10pt}cccc}\toprule
 & \multicolumn{4}{c}{WikiText-2} & \multicolumn{4}{c}{GSM8K} & \multicolumn{4}{c}{Multi-Key}\\
\cmidrule(lr){2-5}\cmidrule(lr){6-9}\cmidrule(lr){10-13}
Model & None & Post & Calib. & \pk{} & None & Post & Calib. & \pk{} & None & Post & Calib. & \pk{}\\\midrule
Qwen2.5-7B & 5.38 & 4.14 & \textbf{1.77} & 1.79 & 5.29 & 4.08 & 1.87 & \textbf{1.58} & 6.25 & 4.10 & 2.09 & \textbf{1.21}\\
Qwen3-4B & 5.41 & 4.15 & \textbf{2.07} & 2.11 & 5.52 & 4.16 & 2.21 & \textbf{1.89} & 5.95 & 4.23 & 2.72 & \textbf{1.61}\\
Llama-3.1-8B & 5.86 & 4.07 & \textbf{1.69} & 1.71 & 5.76 & 4.01 & 1.70 & \textbf{1.50} & 6.62 & 4.01 & 1.91 & \textbf{1.15}\\
GLM-4.6V-Flash & 8.43 & 3.87 & \textbf{2.28} & 2.31 & 9.06 & 3.78 & 2.33 & \textbf{1.98} & 9.02 & 3.72 & 3.01 & \textbf{1.57}\\
Ministral-3-8B & 5.18 & 3.78 & \textbf{1.90} & 1.94 & 5.17 & 3.71 & 1.96 & \textbf{1.74} & 6.31 & 3.69 & 2.16 & \textbf{1.34}\\
Qwen3.5-9B & 4.19 & 3.95 & \textbf{3.48} & 3.62 & 4.30 & 3.81 & 3.51 & \textbf{3.13} & 4.51 & 3.73 & 4.55 & \textbf{3.37}\\
Gemma-4-12B & 3.50 & 4.15 & \textbf{1.63} & 1.65 & 3.50 & 4.16 & 1.78 & \textbf{1.54} & 3.50 & 4.14 & 1.86 & \textbf{1.27}\\\midrule
Average & 5.42 & 4.02 & \textbf{2.12} & 2.16 & 5.51 & 3.96 & 2.19 & \textbf{1.91} & 6.02 & 3.95 & 2.61 & \textbf{1.65}\\\bottomrule
\end{tabular}\end{table}

Table~\ref{tab:offdiag} gives the offset diagnostic behind Section~\ref{sec:prepost}: key error on one WikiText-2 window for each mean, computed either over the whole window or from the first 8{,}192 tokens and then fixed, as \pk{} does.

\begin{table}[H]\centering\small
\caption{Offset Diagnostic. Relative squared key error (\%, median over heads) of TurboQuant's 3-bit key quantizer on one WikiText-2 window, for each mean computed over the whole window or from the first 8{,}192 tokens and then fixed. The fixed pre-RoPE mean is \pk{}. Freezing cost: increase in error from fixing the mean.}\label{tab:offdiag}
\begin{tabular}{lccccccc}\toprule
 & & \multicolumn{2}{c}{Post-RoPE Mean} & \multicolumn{2}{c}{Pre-RoPE Mean} & \multicolumn{2}{c}{Freezing Cost}\\
\cmidrule(lr){3-4}\cmidrule(lr){5-6}\cmidrule(lr){7-8}
Model (Window) & No Mean & Whole Window & Fixed & Whole Window & Fixed (\pk{}) & Post-RoPE & \pk{}\\\midrule
Qwen2.5-7B (32K) & 5.25 & 3.35 & 3.79 & 1.72 & 1.79 & +13\% & +4\%\\
Qwen3-4B (32K) & 5.14 & 3.31 & 3.80 & 1.97 & 2.06 & +15\% & +5\%\\
Llama-3.1-8B (32K) & 5.66 & 3.36 & 3.80 & 1.60 & 1.67 & +13\% & +4\%\\
Llama-3.1-8B (128K) & 4.56 & 3.32 & 4.29 & 1.24 & 1.32 & +29\% & +6\%\\
Ministral-3-8B (32K) & 5.09 & 3.37 & 3.62 & 1.86 & 1.93 & +7\% & +4\%\\
Qwen3.5-9B (32K) & 4.18 & 3.41 & 3.75 & 3.19 & 3.43 & +10\% & +8\%\\
Gemma-4-12B (32K) & 3.44 & 3.39 & 3.80 & 1.61 & 1.63 & +12\% & +1\%\\\bottomrule
\end{tabular}\end{table}

\section{RaBitQ}\label{sec:rbqapp}
We find that the offset also inflates the error of RaBitQ \citep{gao2024rabitq,gao2025multibit}, which quantizes each vector after a random rotation, as in our analysis. First, we quantize keys with RaBitQ's official library at 1 to 4 bits, on the windows of Table~\ref{tab:keyerr}. Removing the offset cuts key error by the factor $1/(1-\rho)$ from Section~\ref{sec:offset}: on Llama-3.1-8B, the predicted factor is 4.45 and the measured one 4.44, and the two agree to within 18\% on every text and model.

We then use RaBitQ as a KV cache quantizer, with the setting and released code of \citet{gao2026revisiting}. In each head, the 32 channels with the largest norm get one more bit than the rest, which gives 2.5 or 3.5 bits per key element. As shown in Table~\ref{tab:rbq}, \pk{} lowers the attention-score error of this quantizer by 2.4--4.9$\times$ on the six standard-attention models, within 17\% of $1/(1-\rho)$, at both widths. For example, on Llama-3.1-8B at 2.5 bits, the score error drops from 10.2\% to 2.3\%. Moreover, \pk{}'s mean leaves 1.6--2.3$\times$ less score error than a post-RoPE mean over the whole prompt. However, on the hybrid Qwen3.5-9B, whose offset is small, the reduction is 1.3$\times$. These results suggest that the offset, and the gain from removing it before RoPE, carry over to quantizers whose rotation matches our analysis.

\begin{table}[H]\centering\footnotesize
\caption{RaBitQ With and Without the Offset, on the windows of Table~\ref{tab:keyerr}, averaged over WikiText-2, GSM8K and multi-key prompts. Predicted: $1/(1-\rho)$. Library: key error with no mean divided by key error with \pk{}, RaBitQ's official library (median over heads; the same at 1 to 4 bits, 3 bits shown). 2.5-Bit and 3.5-Bit: relative squared error (\%) of the attention scores, RaBitQ in the KV cache framework of \citet{gao2026revisiting}, with no mean, a post-RoPE mean over the whole prompt, and \pk{}.}\label{tab:rbq}
\setlength{\tabcolsep}{2.5pt}\begin{tabular}{lcccccccc}\toprule
 & & & \multicolumn{3}{c}{2.5-Bit Score Error} & \multicolumn{3}{c}{3.5-Bit Score Error}\\
\cmidrule(lr){4-6}\cmidrule(lr){7-9}
Model & Predicted & Library & None & Post & \pk{} & None & Post & \pk{}\\\midrule
Qwen2.5-7B & 3.92 & 4.08 & 11.80 & 5.36 & \textbf{2.61} & 3.61 & 1.69 & \textbf{0.82}\\
Qwen3-4B & 3.24 & 3.48 & 6.71 & 3.92 & \textbf{2.19} & 2.18 & 1.25 & \textbf{0.69}\\
Llama-3.1-8B & 4.45 & 4.44 & 10.18 & 5.06 & \textbf{2.31} & 2.91 & 1.56 & \textbf{0.70}\\
GLM-4.6V-Flash & 5.60 & 5.35 & 15.12 & 5.57 & \textbf{3.71} & 4.36 & 1.73 & \textbf{1.14}\\
Ministral-3-8B & 3.42 & 3.43 & 8.23 & 5.13 & \textbf{2.70} & 2.37 & 1.54 & \textbf{0.81}\\
Qwen3.5-9B & 1.43 & 1.31 & 5.26 & 4.14 & \textbf{3.80} & 1.53 & 1.20 & \textbf{1.13}\\
Gemma-4-12B & 2.28 & 2.38 & 4.53 & 4.42 & \textbf{1.93} & 1.42 & 1.38 & \textbf{0.61}\\\bottomrule
\end{tabular}\end{table}

\section{Next-Token KL by Generation Depth}\label{sec:klapp}
We teacher-force each quantized model on the 16-bit greedy traces of all 60 AIME problems, truncated at 16{,}384 tokens, and measure the KL divergence from the 16-bit next-token distribution at every generated token. Table~\ref{tab:klapp} reports, for each range of generated tokens, the mean KL with \pk{}'s mean divided by the mean KL with the calibrated mean (TurboQuant). Below 1, \pk{} is closer to 16-bit precision. \pk{} is closer on R1-Distill-Llama-8B at every depth. The calibrated mean is closer on Phi-4-Reasoning at every depth, and on Qwen3-4B beyond 8K generated tokens. Against the post-RoPE mean, \pk{} is closer on all three models. Beyond 8K tokens on Qwen3-4B, the two have about the same mean KL, but \pk{} is closer on 41 of 48 traces. None of these differences changes AIME accuracy (Table~\ref{tab:aimecal}).

\begin{table}[H]\centering\small
\caption{KL With \pk{}'s Mean Relative to Each Alternative, on AIME Traces. Ratio of mean next-token KL (\pk{} / alternative), TurboQuant, 60 problems; traces shorter than a range are left out of it. Overall int4 ratios against the calibrated mean: 1.03 (Qwen3-4B), 0.86 (R1-Distill-Llama-8B), 1.11 (Phi-4-Reasoning).}\label{tab:klapp}
\begin{tabular}{llcccccc}\toprule
Alternative & Model & 0--1K & 1--2K & 2--4K & 4--8K & 8--16K & Overall\\\midrule
Calibrated & Qwen3-4B & 0.88 & 0.96 & 1.00 & 1.04 & 1.67 & 1.10\\
 & R1-Distill-Llama-8B & 0.84 & 0.91 & 0.85 & 0.80 & 0.87 & 0.85\\
 & Phi-4-Reasoning & 1.13 & 1.20 & 1.21 & 1.15 & 1.17 & 1.17\\\midrule
Post-RoPE & Qwen3-4B & 0.78 & 0.86 & 0.82 & 0.78 & 0.99 & 0.80\\
 & R1-Distill-Llama-8B & 0.89 & 0.85 & 0.77 & 0.70 & 0.61 & 0.69\\
 & Phi-4-Reasoning & 0.86 & 0.80 & 0.78 & 0.72 & 0.71 & 0.75\\\bottomrule
\end{tabular}\end{table}

\section{Key-Bias Control}\label{sec:biasapp}
Two of our models add a learned bias to every key: Qwen2.5-7B and GLM-4.6V-Flash. A bias is part of the offset, so we test whether subtracting the bias alone, before RoPE and added back the same way, is enough. On Qwen2.5-7B, the bias accounts for most of the offset, and subtracting it alone matches \pk{} on multi-key retrieval. On GLM-4.6V-Flash, it reaches 69\% against 78\% with TurboQuant, which is lower but not significantly. Under TQ-All (4-Bit), subtracting the bias alone reaches 79\% against 82\% for \pk{} on Qwen2.5-7B and 83\% against 87\% on GLM-4.6V-Flash, and neither difference is significant. On next-token KL, subtracting the bias alone is worse than \pk{} in all four model-and-format pairs. The other models we evaluate have no key bias, so \pk{}'s rescues there cannot come from one.

\begin{table}[H]\centering\small
\caption{Subtracting Only the Key Bias. Multi-key retrieval (\%, 100 prompts) and next-token KL on WikiText-2 (32K-token windows), in our reimplementations.}\label{tab:biasapp}
\begin{tabular}{llccccc}\toprule
 & & \multicolumn{3}{c}{Multi-Key} & \multicolumn{2}{c}{KL}\\
\cmidrule(lr){3-5}\cmidrule(lr){6-7}
Model & Format & Alone & Bias Only & \pk{} & Bias Only & \pk{}\\\midrule
Qwen2.5-7B (32K) & TQ-All (k3v4) & 0 & 81 & 81 & .0304 & .0255\\
 & int4 & 0 & 83 & 82 & .0111 & .0101\\\midrule
GLM-4.6V-Flash (128K) & TQ-All (k3v4) & 18 & 69 & 78 & .0574 & .0448\\
 & int4 & 67 & 83 & 84 & .0225 & .0184\\\bottomrule
\end{tabular}\end{table}

\section{Implementation Checks}\label{sec:checks}
\paragraph{Reimplementations.} Our PyTorch copies of vLLM's int4 and TurboQuant quantizers reproduce vLLM's own kernels on real keys and values of Llama-3.1-8B: the rotations are identical, 0.76\% (int4) and 0.07\% (TurboQuant) of codes land one level apart because of rounding at bin boundaries, and the relative quantization error agrees to four decimals (int4 keys 0.0982 against 0.0982; TurboQuant keys 0.1807 against 0.1807). On tasks, real llama.cpp and our reimplementation both collapse Qwen2.5-7B on GSM8K to 0.0\% under q4\_0. Our 4-bit reimplementation also matches vLLM's 4-bit preset on Llama-3.1-8B multi-key retrieval with every layer quantized: both score 45\%, and they agree on 90 of the 100 prompts.

\paragraph{vLLM prototype.} We validated the prototype at five levels, for TurboQuant and int4 separately. (1) Unit tests: the mean $c$ is bit-identical to the reimplementation, and stored codes agree on at least 99.99\% of elements. (2) With \pk{} switched off, the patched engine produces generations identical to stock vLLM on 110 of 110 prompts (100 GSM8K, 10 RULER at 32K). (3) On Llama-3.1-8B, Qwen3-4B, Phi-4-Reasoning and Qwen2.5-7B, the mean in the cache is bit-identical to the reimplementation. At most 0.02\% (TurboQuant) and 0.16\% (int4) of stored key codes differ, because the prototype computes rotation angles in higher precision, and the quantization error is unchanged. (4) Under teacher forcing with CUDA graphs, the next-token disagreement and KL between the prototype and the reimplementation are at most 0.85 times those between stock vLLM and the reimplementation without \pk{}. (5) On GSM8K with Qwen2.5-7B and CUDA graphs, the prototype scores 79.5\% against 78.9\% for the reimplementation with TurboQuant, and 78.9\% against 80.4\% with int4, and neither difference is significant. For int4 on Phi-4-Reasoning, stock vLLM's Hadamard kernel turns some finite keys into NaN values, so all Phi-4-Reasoning int4 runs, with and without \pk{}, use vLLM's fp32 rotation instead. The AIME results use an earlier version of the prototype with the same cache format and the same mean. The checks above and Table~\ref{tab:throughput} use the current version, which has faster kernels and CUDA graph support.

\paragraph{Throughput.} Table~\ref{tab:throughput} compares decode and prefill throughput with \pk{} switched off and on, on Llama-3.1-8B with every layer quantized. Both sides run vLLM 0.31.0 with CUDA graphs, vLLM's default, on random-token prompts with 256 output tokens. Each cell is the median of three runs on one RTX PRO 6000, and decode throughput is summed over all requests. For a single request, \pk{} slows decoding by 1.02 to 1.06 times for both formats. With many requests, the cost reaches 1.06 times for TurboQuant and 1.23 times for int4, because for batched int4 the add-back runs as a separate step before vLLM's attention kernel. Fusing the two would require a new batched int4 attention kernel, which we leave to future work.

For int4 prefill, the prototype first dequantizes the cached keys and values, adds the offset back once per key and then runs vLLM's standard attention kernel, as vLLM's TurboQuant path already does. vLLM's own int4 prefill instead attends directly on the packed cache. As a result, int4 prefill with \pk{} takes only 0.27 to 0.63 times as long as stock int4 prefill, while TurboQuant prefill slows by at most 1.04 times.

\begin{table}[H]\centering\small
\caption{Throughput of the vLLM Prototype on Llama-3.1-8B With Every Layer Quantized. Decode in tokens per second, prefill in seconds; \pk{} off $\rightarrow$ on (ratio).}\label{tab:throughput}
\begin{tabular}{llcc}\toprule
Format & Context $\times$ Requests & Decode & Prefill\\\midrule
TurboQuant & 8K $\times$ 1 & 65.7 $\rightarrow$ 64.3 (1.02$\times$) & 0.38 $\rightarrow$ 0.39 (1.03$\times$)\\
TurboQuant & 32K $\times$ 1 & 40.7 $\rightarrow$ 39.3 (1.04$\times$) & 2.13 $\rightarrow$ 2.17 (1.02$\times$)\\
TurboQuant & 120K $\times$ 1 & 17.3 $\rightarrow$ 16.6 (1.04$\times$) & 15.9 $\rightarrow$ 16.3 (1.03$\times$)\\
TurboQuant & 32K $\times$ 8 & 126 $\rightarrow$ 119 (1.06$\times$) & 17.1 $\rightarrow$ 17.4 (1.02$\times$)\\
TurboQuant & 8K $\times$ 32 & 540 $\rightarrow$ 510 (1.06$\times$) & 12.2 $\rightarrow$ 12.6 (1.04$\times$)\\
int4 & 8K $\times$ 1 & 68.2 $\rightarrow$ 66.3 (1.03$\times$) & 0.68 $\rightarrow$ 0.43 (0.63$\times$)\\
int4 & 32K $\times$ 1 & 48.6 $\rightarrow$ 46.5 (1.05$\times$) & 6.21 $\rightarrow$ 2.33 (0.38$\times$)\\
int4 & 120K $\times$ 1 & 23.9 $\rightarrow$ 22.6 (1.06$\times$) & 68.0 $\rightarrow$ 18.1 (0.27$\times$)\\
int4 & 32K $\times$ 8 & 240 $\rightarrow$ 195 (1.23$\times$) & 49.6 $\rightarrow$ 18.7 (0.38$\times$)\\
int4 & 8K $\times$ 32 & 906 $\rightarrow$ 782 (1.16$\times$) & 21.9 $\rightarrow$ 13.5 (0.62$\times$)\\\bottomrule
\end{tabular}\end{table}

\section{Mean Ablation Details}\label{sec:ablapp}
Table~\ref{tab:ablgsm} repeats the post-RoPE comparison of Section~\ref{sec:ablation} on GSM8K, and Table~\ref{tab:aimecal} compares the calibrated mean with \pk{} on AIME. Table~\ref{tab:abl4} repeats the multi-key comparison of Table~\ref{tab:ablation} under TQ-All (4-Bit).

\begin{table}[H]\centering\small
\caption{GSM8K Strict Accuracy (\%) With a Post-RoPE Mean, on every cell where \pk{} significantly rescues a format in Table~\ref{tab:gsm8k}, except TQ-All (k3v4) on Llama-3.1-8B, in our reimplementations. Both means come from the first prompt chunk.}\label{tab:ablgsm}
\begin{tabular}{llccc}\toprule
Model & Format & Alone & Post-RoPE & \pk{}\\\midrule
Qwen2.5-7B & TQ-All (k3v4) & 0.0 & 79.0 & 78.9\\
Qwen2.5-7B & int4 & 0.0 & 78.8 & 80.4\\
Qwen2.5-7B & q4\_0 & 0.0 & 79.5 & 80.3\\
Qwen3-4B & TQ-All (k3v4) & 48.4 & 82.0 & 82.9\\\bottomrule
\end{tabular}\end{table}

\begin{table}[H]\centering\small
\caption{Multi-Key Accuracy (\%) With Each Mean Under TQ-All (4-Bit), on every cell where \pk{} significantly rescues it in Table~\ref{tab:maxctx} (100 prompts), in our reimplementations. $^\dagger$: significantly below \pk{} ($p<.05$); no alternative is significantly better than \pk{}.}\label{tab:abl4}
\begin{tabular}{lcccc}\toprule
 & Qwen2.5-7B & Qwen3-4B & Llama-3.1-8B & GLM-4.6V-Flash\\
Method & (32K) & (32K) & (128K) & (128K)\\\midrule
Alone & 0 & 77 & 45 & 66\\
+ Post-RoPE & 77 & 95 & 55$^\dagger$ & 80\\
+ Calibrated & 82 & 96 & 42$^\dagger$ & 82\\
+ \pk{} & 82 & 94 & 67 & 87\\\bottomrule
\end{tabular}\end{table}

\begin{table}[H]\centering\small
\caption{AIME 2024 and 2025 Combined (Problems Solved, of 60) With a Mean Calibrated on WikiText-2 in Place of \pk{}'s, in our vLLM prototype. $p$: exact McNemar test.}\label{tab:aimecal}
\setlength{\tabcolsep}{4pt}\begin{tabular}{llccc}\toprule
Model & Format & Calibrated & \pk{} & $p$\\\midrule
Qwen3-4B & TQ-All (k3v4) & 36 & 38 & .79\\
Qwen3-4B & int4 & 35 & 37 & .75\\
R1-Distill-Llama-8B & TQ-All (k3v4) & 18 & 15 & .55\\
R1-Distill-Llama-8B & int4 & 15 & 21 & .07\\
Phi-4-Reasoning & TQ-All (k3v4) & 37 & 35 & .80\\
Phi-4-Reasoning & int4 & 41 & 40 & 1.0\\\bottomrule
\end{tabular}\end{table}

Table~\ref{tab:caps} shows how many prompt tokens \pk{} needs to estimate its mean.

\begin{table}[H]\centering\small
\caption{Multi-Key Accuracy (\%) With \pk{}'s Mean Estimated From Only the First $n$ Prompt Tokens, on the cells of Table~\ref{tab:ablation} (100 prompts), in our reimplementations. The last column is \pk{}'s default, the first 8{,}192-token chunk. $^\dagger$: significantly below the default ($p<.05$).}\label{tab:caps}
\begin{tabular}{llcccc}\toprule
Model & Format & First 64 & First 256 & First 1{,}024 & First 8{,}192 (\pk{})\\\midrule
Qwen2.5-7B (32K) & TQ-All (k3v4) & 71$^\dagger$ & 79 & 79 & 81\\
Qwen2.5-7B (32K) & int4 & 83 & 82 & 80 & 82\\
Qwen3-4B (32K) & TQ-All (k3v4) & 95 & 92 & 94 & 92\\
Llama-3.1-8B (128K) & TQ-All (k3v4) & 26$^\dagger$ & 38 & 52 & 48\\
GLM-4.6V-Flash (128K) & TQ-All (k3v4) & 70 & 72 & 80 & 78\\
GLM-4.6V-Flash (128K) & int4 & 82 & 80 & 79 & 84\\
Ministral-3-8B (256K) & TQ-All (k3v4) & 41 & 50 & 51 & 49\\\bottomrule
\end{tabular}\end{table}

\section{Layer Ablation}\label{sec:layerapp}
Table~\ref{tab:layerabl} applies \pk{} to selected layers only, and separately keeps either the keys or the values in 16-bit precision. In every row, keeping keys in 16-bit precision recovers the loss and keeping values does not, so the damage is in the keys.

\begin{table}[H]\centering\small
\caption{Multi-Key Accuracy (\%) When \pk{} Is Applied to Selected Layers, or When Keys or Values Are Kept in 16-Bit Precision (100 prompts, TQ-All (k3v4), in our reimplementations).}\label{tab:layerabl}
\setlength{\tabcolsep}{3pt}\begin{tabular}{lccccccc}\toprule
 & & Format & \multicolumn{3}{c}{\pk{} On} & 16-Bit & 16-Bit\\\cmidrule(lr){4-6}
Model (Context) & 16-Bit & Alone & First Layer & Last Layer & All Layers & Keys & Values\\\midrule
Qwen2.5-7B (32K) & 83 & 0 & 72 & 0 & 81 & 82 & 0\\
Qwen3-4B (32K) & 97 & 0 & 91 & 0 & 92 & 97 & 0\\
Llama-3.1-8B (128K) & 68 & 26 & 25 & 25 & 48 & 58 & 31\\
GLM-4.6V-Flash (128K) & 84 & 18 & 17 & 18 & 78 & 85 & 19\\
Ministral-3-8B (256K) & 70 & 29 & 31 & 32 & 49 & 69 & 31\\\bottomrule
\end{tabular}\end{table}

\section{Further Limitations}\label{sec:limapp}
\pk{} removes one cause of accuracy loss, and some losses remain. On multi-key retrieval, Llama-3.1-8B stays below 16-bit precision with \pk{} (48\% against 68\%), as does Ministral-3-8B under TQ-All (k3v4) (49\% against 70\%). With int4 at 256K tokens, \pk{} does not recover Ministral-3-8B (57\% against 70\%). On Ministral-3-8B, k3v4 with \pk{} also stays below TQ-All (4-Bit) on multi-key retrieval (49\% against 58\%), so there the extra key bit helps more than removing the offset. On GLM-4.6V-Flash common-words extraction, TQ-All (4-Bit) already matches 16-bit precision, and \pk{} lowers it from 61.4\% to 56.1\%. Quantizing every layer also has a cost on one task: on Qwen3-4B common-words extraction, \pk{} raises TQ-All (k3v4) from 3.4\% to 51.3\% but stays below TQ-Skip (k3v4) (59.3\%), which stores four layers in 16-bit precision. Where a format does not damage the model, as for R1-Distill-Llama-8B and Phi-4-Reasoning on AIME and for the hybrid Qwen3.5-9B, there is nothing for \pk{} to recover.

\pk{} also fixes its mean after the first chunk and does not update it during generation. As a result, a mean calibrated offline gives lower next-token KL than \pk{} on Phi-4-Reasoning and, past 8K generated tokens, on Qwen3-4B, although this costs no AIME accuracy (Appendix~\ref{sec:klapp}).

Finally, our evaluation has limits. AIME has only 60 problems, decoded greedily, so small differences between formats are not significant. Most experiments use our PyTorch reimplementations of each format. Our vLLM prototype covers TurboQuant and int4, and it currently requires prefix caching to be off. It builds on vLLM's existing attention kernels rather than adding new ones. It slows decoding by up to 1.06 times for TurboQuant and 1.23 times for int4, and slows TurboQuant prefill by at most 1.04 times, on one RTX PRO 6000 GPU (Appendix Table~\ref{tab:throughput}). However, int4 prefill becomes faster than in stock vLLM, because the prototype dequantizes the cache before attention. Likewise, computing the mean over a fixed prefix of 256 to 1{,}024 tokens would let requests that share that prefix reuse cached prefixes, and Table~\ref{tab:caps} shows that such a mean is never significantly worse than our default. We do not compare against methods that change the cache layout, such as KIVI or KVQuant, because \pk{} is designed to keep the shipped format unchanged.

\end{document}